\documentclass[letterpaper]{article} %
\usepackage{aaai2027}  %
\usepackage[hyphens]{url}  %
\usepackage{graphicx} %
\usepackage{natbib}  %
\usepackage{caption} %
\usepackage{amsmath,amssymb}
\usepackage{booktabs}
\usepackage[table]{xcolor}
\newcommand{\up}[1]{(+#1)}
\newcommand{\dn}[1]{($-$#1)}
\graphicspath{{figures/}}

\title{R2E: Reaction-Grounded Catalytic Specifications\\
for All-Atom Enzyme Co-Design}

\author{
Qiaochu Xing\textsuperscript{\rm 1}\equalcontrib,
Hanqi Feng\textsuperscript{\rm 2}\equalcontrib,
Peng Qiu\textsuperscript{\rm 2}\equalcontrib,
Chenhao Zhang\textsuperscript{\rm 3}\equalcontrib,\\
You Fan\textsuperscript{\rm 2,\rm 4},
Xianyang Chen\textsuperscript{\rm 2},
Mutian Li\textsuperscript{\rm 5},
Junqian Zhao\textsuperscript{\rm 6},
Barnabas Poczos\textsuperscript{\rm 2}\corresponding
}
\affiliations{
\textsuperscript{\rm 1}University of Oxford\\
\textsuperscript{\rm 2}Carnegie Mellon University\\
\textsuperscript{\rm 3}University of Washington\\
\textsuperscript{\rm 4}New York University\\
\textsuperscript{\rm 5}Columbia University\\
\textsuperscript{\rm 6}Institute of Information Engineering, Chinese Academy of Sciences\\
bapoczos@cs.cmu.edu
}

\begin{document}
\maketitle

\begin{abstract}
Reaction-to-enzyme design requires translating reaction knowledge into coordinated protein sequence and all-atom
structure. We introduce \textbf{R2E}, a reaction-grounded co-design framework whose flow-matching model,
\textbf{R2E-Flow}, jointly generates sequence, backbone, and side chains under explicit catalytic specifications.
Agent-RAG compiles reaction mechanisms, three-dimensional intermediates, and retrieved evidence into catalytic
roles, functional-atom contacts, geometric windows, and provenance. R2E-Flow encodes these requirements as structured
conditioning and is trained with direct functional-atom supervision through a frozen all-atom decoder.
R2E checks, refines, and ranks candidates using the same contacts, each traceable to its supporting evidence.
With the generator held fixed, scrambling atom--role assignments disrupts the intended general-base contact.
Under matched sampling, independent refolding of the generated sequences shows a decrease in median histidine
C$\alpha$-RMSD from $1.30$ to $0.76$~\AA{} after adaptation. In the chloramphenicol acetyltransferase (CAT) case,
test-time refinement raises joint catalytic-contact satisfaction from $16\%$ to $84\%$, measured after restraint release.
Across CAT and AadA, the same framework identifies and corrects geometric deviations in opposite directions
using specifications constructed without the target structures.
\end{abstract}

\section{Introduction}

Enzyme catalysis depends on a small set of precisely organized functional atoms embedded in a globally stable
protein scaffold. Designing an enzyme therefore requires more than producing a fold. It requires an active site
whose residue identities, functional atoms, and inter-atomic distances support a specific reaction coordinate, with
backbone, sequence, and side chains mutually consistent.

\begin{figure}[t]
\centering
\includegraphics[width=\columnwidth]{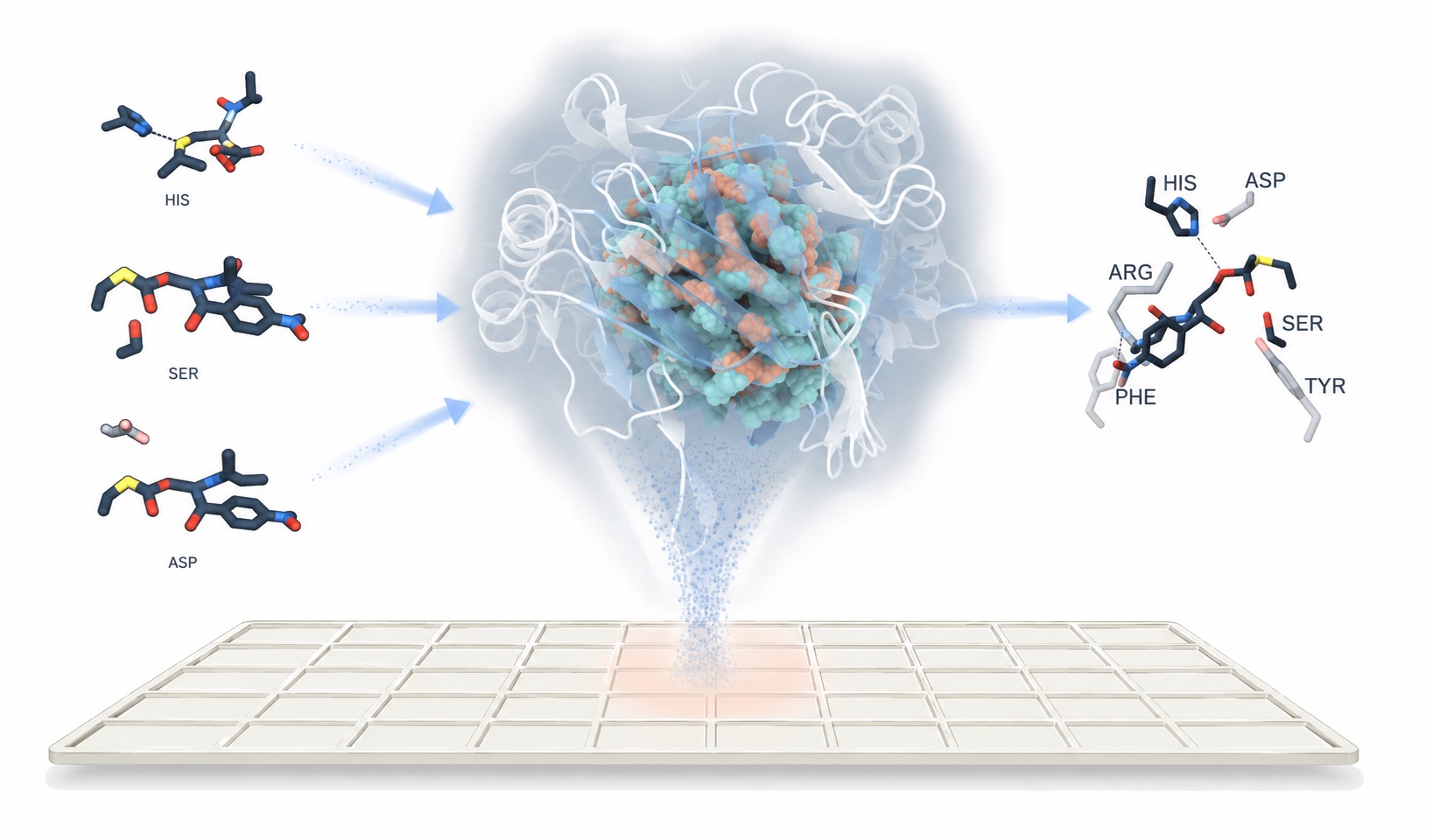}
\caption{Conceptual overview. R2E derives contact requirements from reaction evidence (left).
R2E-Flow generates a candidate around the reaction intermediate (centre). Each contact is then checked
against its evaluation window (right). Figure~\ref{fig:overview} gives the concrete pipeline.}
\label{fig:loop}
\end{figure}

\begin{figure*}[t]
\centering
\includegraphics[width=\textwidth]{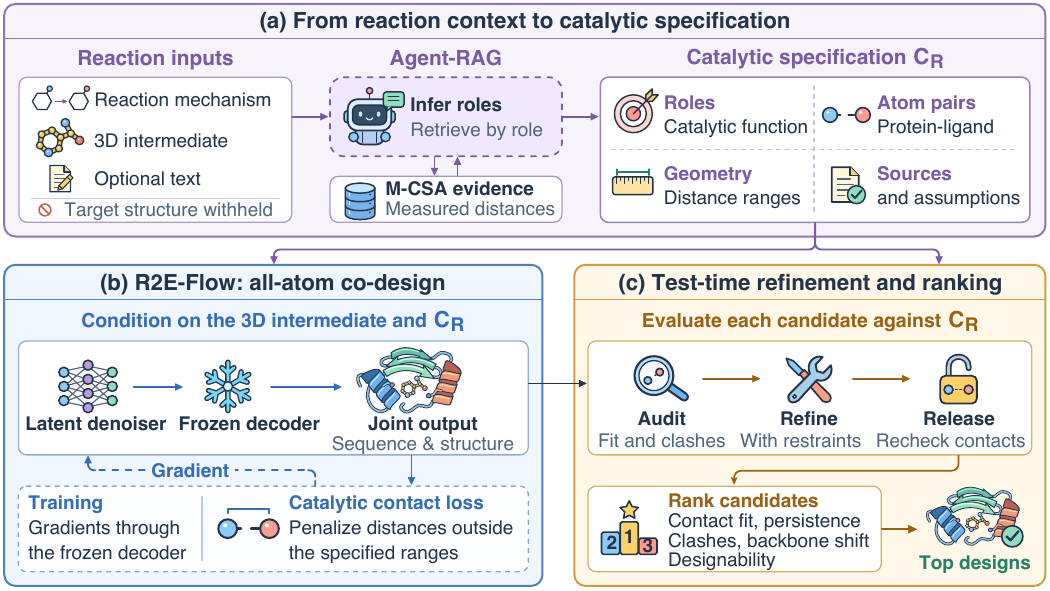}
\caption{The R2E pipeline. Agent-RAG compiles reaction mechanism, intermediate, and role-matched evidence into $C_R$,
which conditions and supervises R2E-Flow and guides test-time realization. Target-enzyme coordinates are withheld.}
\label{fig:overview}
\end{figure*}

Existing enzyme-design pipelines occupy two complementary regimes. Motif-conditioned methods scaffold expert- or
quantum-derived catalytic geometries~\citep{theozyme}, offering explicit control but assuming the arrangement is
already known~\citep{rosettamatch,rosetta3enz,kemp,retroaldol,rfdiffusion,rfaa,rfd2,riffdiff,chroma,proteina,laproteina},
with ligand-aware inverse folding completing the sequence afterwards~\citep{proteinmpnn,ligandmpnn}.
Reaction-conditioned methods instead begin from a substrate or reactive intermediate, but leave catalytic
organization implicit inside the generator~\citep{disco,enzygen,enzymeflow}. Neither exposes a reaction-derived geometric object that can be
inspected, supervised, perturbed, and reused after generation. Constructing one conventionally remains
reaction-specific and labor-intensive because catalytic roles, functional-atom pairs, and target geometries differ
across reactions. R2E derives explicit catalytic requirements from reaction-level evidence and uses them to condition
and supervise all-atom generation.

\paragraph{R2E.} We introduce a reaction-grounded framework whose flow-matching model, \emph{R2E-Flow}, jointly
generates sequence, backbone, and side chains around a reaction intermediate. Agent-RAG constructs explicit
catalytic specifications from mechanism and measured evidence. These specifications enter R2E-Flow as structured
conditions, while a differentiable frozen decoder exposes the specified functional atoms for direct training
supervision. The same catalytic roles, atom relations, and target ranges guide subsequent diagnosis and correction
(Figures~\ref{fig:loop} and~\ref{fig:overview}).

\paragraph{Contributions.}
\begin{enumerate}
\item \textbf{Agentic reaction-to-specification compilation.} A target-structure-blind Agent-RAG pipeline maps a
reaction intermediate and mechanism to catalytic roles, retrieves role-matched evidence, and measures a
machine-readable catalytic specification. Numerical targets are measured rather than generated by the language
model, and unsupported geometric degrees of freedom remain unconstrained.
\item \textbf{Specification-conditioned all-atom flow matching.} R2E-Flow jointly generates sequence, backbone, and
side chains under structured catalytic conditioning. A differentiable latent-to-atom path decodes clean-state predictions through a frozen autoencoder,
directly supervising the functional atoms named by the specification. Training uses ${\sim}9{,}300$ valid
protein--ligand sites filtered from more than $50{,}000$ complexes.
\item \textbf{Closed-loop control and validation.} Specification perturbations establish
conditional control; independent refolding shows adaptation-related improvements in local organization;
and restraint--release refinement raises joint
catalytic-contact satisfaction from $16\%$ to $84\%$ in CAT. The same specification supports generation,
supervision, and correction across CAT and AadA.
\end{enumerate}
\section{The R2E Model}

\paragraph{Setup.} An agent $\mathcal{A}$ turns a reaction $R$ and a database $\mathcal{D}$ into a specification
$C_R=\mathcal{A}(R,\mathcal{D})=\{(r_k,a_k^{\mathrm{prot}},a_k^{\mathrm{lig}},[d_k^-,d_k^+],\rho_k)\}_{k=1}^{K}$
of roles, functional atom pairs, target ranges, and evidence. R2E-Flow samples
$P\sim p_\theta(P\mid X_{\mathcal{L}},C_R)$ around the intermediate $X_{\mathcal{L}}$, and test-time compute returns
$P^\star=\mathrm{Select}(\mathrm{Relax}(P;C_R))$.

\subsection{Reaction-to-Catalytic Specification}
\paragraph{From mechanism to executable geometry.} A reaction mechanism describes a chemical transformation,
whereas a protein generator requires explicit atom-level geometry. R2E bridges this representation gap with a
schema-constrained compiler that resolves which intermediate atoms are reactive, which catalytic roles the mechanism
requires, and which protein functional atoms can realize those roles at empirically supported distances. Its output
is not a copied three-dimensional motif, but a minimal specification of role-bearing atom pairs, target ranges,
uncertainty, and provenance. Geometric degrees of freedom not determined by evidence remain available to the
generator.

Four steps do the work, and each asks a question about the reaction rather than about a particular enzyme.
\emph{Which atoms react} follows from the intermediate's connectivity: bond changes, formal charges, nucleophile and
leaving group. \emph{What assistance the reaction needs} follows from textbook mechanism, since a nucleophile that
must be deprotonated needs a general base, a developing negative charge on oxygen needs an oxyanion stabilizer, and
a charged phosphate-like intermediate needs metal assistance. This names the chemical help before any residue is
chosen. \emph{Which protein atom provides it} follows from established residue chemistry, mapping general base to
His\,NE2 or a Glu/Asp carboxylate oxygen, hydrogen-bond stabilization to Ser\,OG or a backbone amide, and metal
coordination to carboxylate oxygens. Only \emph{how far apart} remains: for each realized contact the agent
retrieves same-reaction-class enzymes~\citep{rag}, locates the corresponding role-bearing pair, and measures its
heavy-atom distance distribution. These measurements define target ranges and uncertainty; no threshold is fitted
on generated designs.

The resulting schema includes, for example, \texttt{\{role: general\_base, residue: HIS, protein\_atom: NE2,
ligand\_atom: O2, distance\_range: [2.6, 3.0], evidence: M-CSA\}}. Each field carries an auditable evidence trace.
Schema validation rejects missing atom identities, unsupported residue--role mappings, or numerical targets without
retrieved measurements.

\paragraph{Division of labor.} The language model orchestrates schema-constrained reasoning but does not generate
numerical geometric targets; distances and tolerances come from retrieval and measurement. Derivation runs inside a
sandbox that aborts on any read of the held-out target, so target-structure blindness is enforced programmatically
rather than by convention. Where evidence defines an admissible range rather than a unique orientation, the
specification records that uncertainty and leaves the remaining degree of freedom to the generator. Where retrieval
fixes a distance and a polar angle but leaves an azimuth free, for instance, the compiler emits the sterically
allowed arc and samples it, letting the protein resolve what the chemistry does not. The compiler resolves
catalytic roles and atom correspondences before measuring geometry, producing explicit requirements that can
condition generation and define functional-atom training targets.

\paragraph{Grounding and protocol.} For CAT, target ranges derive from heavy-atom distance distributions measured
over non-target M-CSA enzymes of the same reaction class. A tighter band is supplied to the generator, a wider
reaction window is used for evaluation, and a separate lower threshold flags over-compression. Held-out target
coordinates are excluded from retrieval and accessed only for validation; the protocol is target-structure-blind
rather than family-blind: related-enzyme evidence supplies role-matched catalytic relations with retained
provenance, without specifying a complete target-derived fold. Specifically, the $[2.6,3.0]$~\AA{} target band summarizes the measured catalytic core,
whereas the wider $[2.4,3.4]$~\AA{} reaction window tests plausible placement and distances below $2.5$~\AA{} flag
over-compression. These quantities come from non-target evidence rather than generated designs.

\subsection{R2E-Flow: Specification-Conditioned All-Atom Co-Design}
\begin{figure*}[t]
\centering
\includegraphics[width=\textwidth]{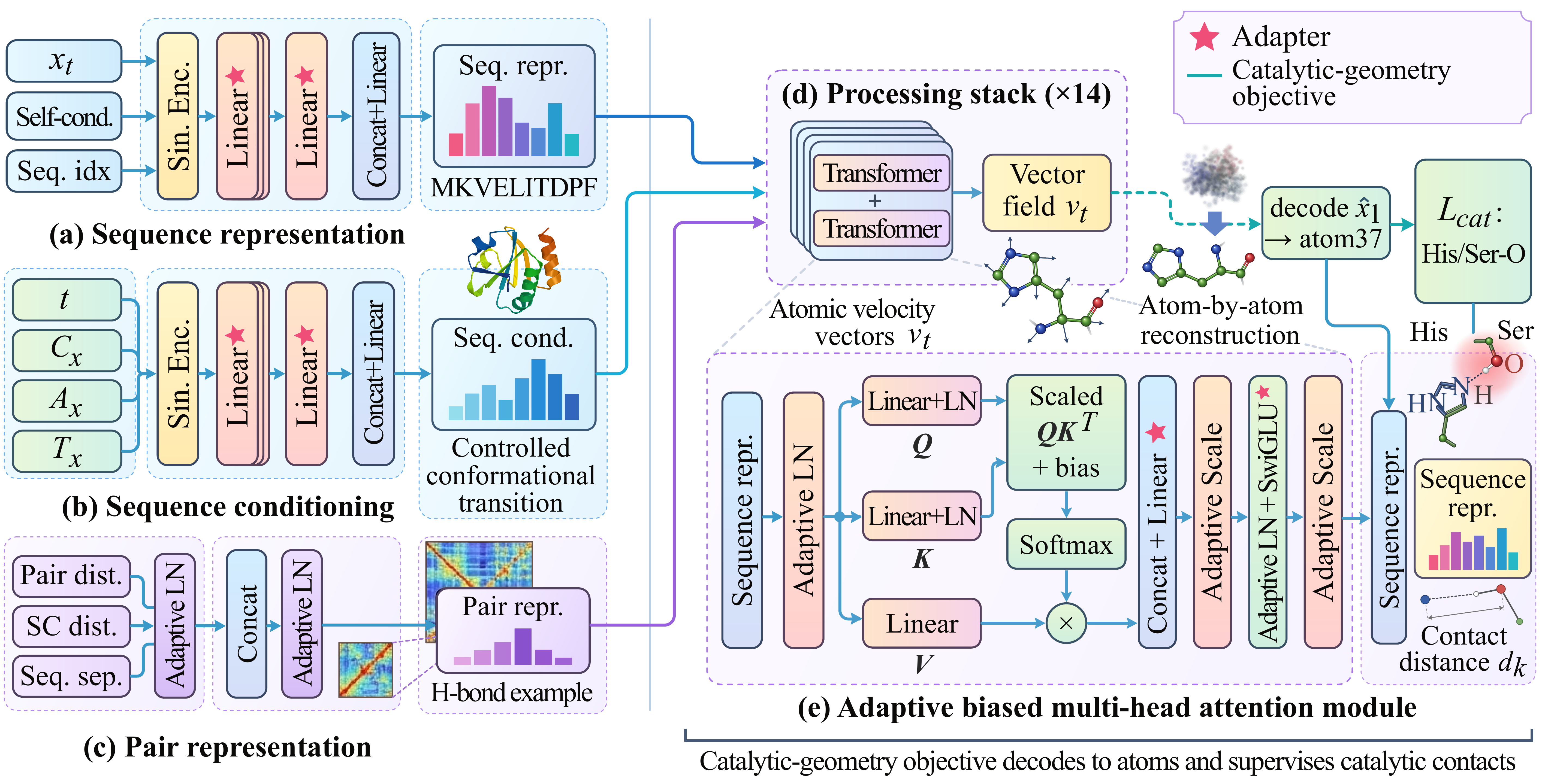}
\caption{R2E-Flow backbone. Sequence, conditioning, and pair tracks feed a Proteina/Complexa-family
transformer~\citep{proteina,laproteina}; stars denote trainable rank-$32$ adapters. The clean-state estimate is
decoded through the frozen autoencoder, allowing $\mathcal{L}_{\mathrm{cat}}$ to supervise specified
functional-atom contacts directly.}
\label{fig:model}
\end{figure*}

Given a reaction intermediate and an executable catalytic specification, \emph{R2E-Flow} jointly generates
amino-acid identity, backbone geometry, and side-chain conformation. Starting from a pretrained Proteina/Complexa-family
latent-flow backbone~\citep{proteina,laproteina}, we introduce structured catalytic conditioning and a decoded
functional-atom objective to train against the reaction-derived requirements.
R2E-Flow represents each residue as an explicit backbone $\mathrm{C}\alpha$ coordinate
$\mathbf{c}_i\in\mathbb{R}^3$ plus an $8$-dimensional latent $\mathbf{z}_i$ encoding the side chain and amino-acid
identity, with a frozen autoencoder mapping to/from all atoms. Generation is conditional flow matching~\citep{flowmatching} with linear
interpolation: with $\mathbf{x}_0\sim\mathcal{N}$ and data $\mathbf{x}_1$,
$\mathbf{x}_t=(1-t)\mathbf{x}_0+t\mathbf{x}_1$, and a transformer denoiser predicts the velocity
$\mathbf{x}_1-\mathbf{x}_0$. The specification enters as structured control: catalytic roles, functional atom
pairs, and target ranges become token features and a pairwise geometric bias, so attention can distinguish
role identity from pairwise target geometry. Decoding this joint representation exposes functional atoms for
catalytic supervision without an intervening inverse-folding or packing stage
(Figure~\ref{fig:model}).

\subsection{Training Objectives}
Three terms adapt the generator. $\mathcal{L}_{\mathrm{FM}}$ is the standard flow-matching velocity loss. The
catalytic constraint is defined between heavy atoms, but side-chain identity and conformation are latent in the
generator state. We therefore recover the clean-state estimate in closed form,
$\hat{\mathbf{x}}_1=\mathbf{x}_t+(1-t)\,v_\theta(\mathbf{x}_t,t,\mathcal{C})$, decode it through the frozen
autoencoder, and evaluate the specified functional-atom distances directly. The soft-band loss penalizes only
distances outside the target interval,
\begin{equation}
\mathcal{L}_{\mathrm{cat}}=\sum_k\left[(d_k^--d_k)_+^2+(d_k-d_k^+)_+^2\right],
\end{equation}
with $(z)_+=\max(z,0)$ and gradients propagated through the frozen decoder into the denoiser. Freezing the decoder
prevents satisfying the objective by deforming the decoder rather than the geometry. The closed-form estimate
requires one forward pass and no ODE rollout during training. This makes the atom-level quantity available where a
backbone-only objective would otherwise require a $\mathrm{C}\alpha$ proxy.

Finally $\mathcal{L}_{\mathrm{phys}}$ penalizes backbone--ligand overlaps inside an exclusion radius. The total
objective is
$\mathcal{L}=\mathcal{L}_{\mathrm{FM}}+\lambda_{\mathrm{cat}}\mathcal{L}_{\mathrm{cat}}+\lambda_{\mathrm{phys}}\mathcal{L}_{\mathrm{phys}}$.
\paragraph{What is trained.} The pretrained backbone and autoencoder remain frozen; training updates $10.85$M
rank-$32$ adapter parameters~\citep{lora} ($\alpha{=}64$) in the denoiser. Both un-adapted and adapted models receive the same
structured specification conditioning, while adaptation additionally optimizes the joint flow, catalytic-contact,
and physical objectives on ${\sim}9{,}300$ complexes. Adapters enter attention and feed-forward
projections, and the catalytic term is warmed up rather than switched on at full weight from the first update.

\subsection{Test-Time Compute: Specification-Guided Realization}
Because $C_R$ remains readable after sampling, R2E spends additional inference-time compute on each
candidate~\citep{ttscaling}. It
first minimizes under harmonic restraints toward the specified ranges, then releases the restraints and re-minimizes
to test whether the geometry persists. Best-of-$N$ selection combines reaction-window satisfaction, post-release
persistence, clashes, backbone displacement, and designability. For AadA, the metal-bearing ligand is held fixed
while the protein is locally relaxed. Acceptance depends on the released structure, so satisfaction
under an active restraint is not counted as success.
\section{Experimental Setup}

\paragraph{Data and reactions.} Starting from ${>}50{,}000$ PLINDER~\citep{plinder} complexes, we retain
${\sim}9{,}300$ entries after ligand-validity, topology, occupancy, chain-assignment, and single-pocket checks; both
target crystals are held out. The two reactions are mechanistically distinct: chloramphenicol acetyltransferase
(\emph{CAT}; acyl transfer, His general base, Ser oxyanion stabilizer) and aminoglycoside adenylyltransferase
(\emph{AadA}; nucleotidyl transfer with two $\mathrm{Mg}$, Glu general base).

\paragraph{Two specification instances.} The \emph{RAG} instance evaluates reaction-to-specification compilation
(\S2.1), while the hand-assembled \emph{AME} instance isolates the effect of specification content through controlled
interventions. Both use the same downstream schema, with interventions compared within the AME instance.

\paragraph{Comparisons.} Table~\ref{tab:master} groups comparisons by what is fixed. Specification interventions
alter only the AME input; adaptation comparisons use identical sampling and evaluation; inference comparisons alter
only test-time intervention, including a classifier-free guidance sweep~\citep{cfg}; and RFdiffusion2 is a protocol-unmatched external reference scored by our pipeline. Rows are therefore read within blocks.

\paragraph{Metrics and statistics.} Catalytic geometry uses functional-atom distance, in-window fraction, joint
satisfaction, and over-compression. Joint satisfaction requires every specified contact to pass its window.
Designability uses ESMFold~\citep{esmfold} sequence refolding: C$\alpha$ self-consistency RMSD (scRMSD) below
$2$~\AA{} indicates sequence--structure consistency. Novelty uses MMseqs2~\citep{mmseqs} identity and Foldseek~\citep{foldseek}
nearest-neighbour TM-score~\citep{tmscore} against AFDB-SwissProt~\citep{afdb}. We report medians and counts. We use Fisher's exact test for fractions and two-sided permutation tests
for continuous measures ($50{,}000$ permutations for TM-scores, $20{,}000$ otherwise). Each design is one independent observation---atoms are never
pooled as replicates---and non-significant differences are called trends. Reported $p$-values are nominal.

\paragraph{Implementation.} The agent retrieves catalytic-role and distance evidence from M-CSA~\citep{mcsa}.
R2E-Flow is initialized from a Proteina/Complexa-family latent flow backbone~\citep{proteina,laproteina} and
adapted as described in \S2.3; sampling integrates the flow ODE in $200$--$400$ steps. Test-time realization uses
OpenMM~\citep{openmm} with the ff14SB force field~\citep{ff14sb} and the GBn2 implicit solvent~\citep{gbn2} under
harmonic catalytic restraints.
\section{Results}

Experiments test compiled geometry against withheld sites, conditional control through specification
interventions, adaptation through independent sequence refolding, and geometric realization after restraint release
(Table~\ref{tab:master}).

\begin{table*}[t]
\centering
{\small
\begin{tabular*}{\textwidth}{@{\extracolsep{\fill}}lrrrrrrrrr@{}}
\toprule
& & \multicolumn{2}{c}{contact (\AA)} & \multicolumn{3}{c}{in reaction window $[2.4,3.4]$~\AA{} (\%)} & & & \\
\cmidrule(lr){3-4}\cmidrule(lr){5-7}
Arm & $n$ & contact 1 & contact 2 & c1 & c2 & joint & clash & design. & nn-TM \\
\midrule
\rowcolor{black!7}
\multicolumn{10}{@{}l}{\emph{Reference}: non-target enzymes of the same reaction class}\\
M-CSA acyl transferases & 12 & 2.83 & 4.92 & 83 & 25 & 17 & 3 & --- & --- \\
\addlinespace[3pt]
\rowcolor{black!7}
\multicolumn{10}{@{}l}{\emph{(A) Specification ablation}: only the input specification varies}\\
intact AME             & 8  & 2.59 & 4.79 & 100 & 0 & 0 & 4 & 87.5 & 0.725 \\
scrambled              & 8  & 5.59 & 4.36 & 0 & 0 & 0 & 12 & 75.0 & 0.793 \\
rigid-displaced        & 8  & 8.25 & 14.99 & 0 & 12 & 0 & 4 & 62.5 & 0.721 \\
\addlinespace[3pt]
\rowcolor{black!7}
\multicolumn{10}{@{}l}{\emph{(B) Adaptation ablation}: identical sampling}\\
un-adapted base        & 48 & 2.36 & 2.34 & 31 & 44 & 15 & 6 & 60.4 & 0.643 \\
$+$\,contact           & 47 & 2.36 & 2.23 & 28 & 26 & 9 & 15 & 75.0 & 0.535 \\
\addlinespace[3pt]
\rowcolor{black!7}
\multicolumn{10}{@{}l}{\emph{(C) Inference-time intervention}: weights unchanged}\\
no intervention        & 8  & 2.54 & 4.43 & 100 & 0 & 0 & 2 & 62.5 & 0.793 \\
guidance ($w$ sweep)   & 12 & 2.56 & 4.18 & 100 & 0 & 0 & 3 & 58.3 & 0.787 \\
refinement, exemplar   & 1  & 3.15 & 3.00 & 100 & 100 & 100 & 0 & 100 & 0.685 \\
\addlinespace[3pt]
\rowcolor{black!7}
\multicolumn{10}{@{}l}{\emph{(D) Second reaction class}: AadA; contacts read Glu--O14 / Mg coordination}\\
AadA, generated & 8 & 3.68 & 6.55 & 0 & 0 & 0 & 12 & 62.5 & 0.632 \\
\quad after TTC & 8 & 2.65 & 3.10 & 75 & 75 & 50 & 2 & 75.0 & 0.629 \\
\addlinespace[3pt]
\rowcolor{black!7}
\multicolumn{10}{@{}l}{\emph{(E) External reference}: protocol not matched}\\
RFdiffusion2           & 16 & 2.79 & 2.30 & 100 & 0 & 0 & 1 & 50.0 & 0.832 \\
\bottomrule
\end{tabular*}
}
\caption{Measured arms grouped by what each comparison holds fixed. Contacts 1/2 are His-NE2$\to$O2 and
Ser-OG$\to$O6, except for AadA (Glu-OE$\to$O14 and closest protein--$\mathrm{Mg}$). Contacts and nn-TM are medians;
in-window and designability are percentages. Clash counts exclude specified catalytic pairs. The M-CSA row is a
scale reference; blocks are interpreted within, not across, protocols.}
\label{tab:master}
\end{table*}

\subsection{Catalytic Specifications Control Generated Geometry}

\paragraph{Agreement with withheld catalytic sites.} Across four contacts in CAT and AadA, the atom placements
derived by Agent-RAG have RMSDs of $0.25$--$1.90$~\AA{} relative to the withheld catalytic sites after alignment
(Table~\ref{tab:spec}). The specifications capture reaction-specific relationships between functional atoms
while leaving the surrounding protein structure free to vary.

\begin{table}[t]
\centering
{\small
\begin{tabular*}{\columnwidth}{@{\extracolsep{\fill}}llcrr@{}}
\toprule
Reaction & Role & Atom pair & Target (\AA) & Dev.\ (\AA) \\
\midrule
CAT  & gen.\ base & His\,NE2--O2 & 2.6--3.0 & 1.28 \\
CAT  & oxyanion   & Ser\,OG--O6  & 2.6--3.0 & 0.25 \\
AadA & gen.\ base & Glu\,OE--O14 & ${\approx}2.81$ & 1.90 \\
AadA & metal      & O--Mg        & ${\approx}2.1$  & 1.64 \\
\bottomrule
\end{tabular*}
}
\caption{Agent-derived specifications against withheld catalytic sites. Dev.\ is atom-placement RMSD after
alignment.}
\label{tab:spec}
\end{table}

\begin{figure}[t]
\centering
\includegraphics[width=\columnwidth]{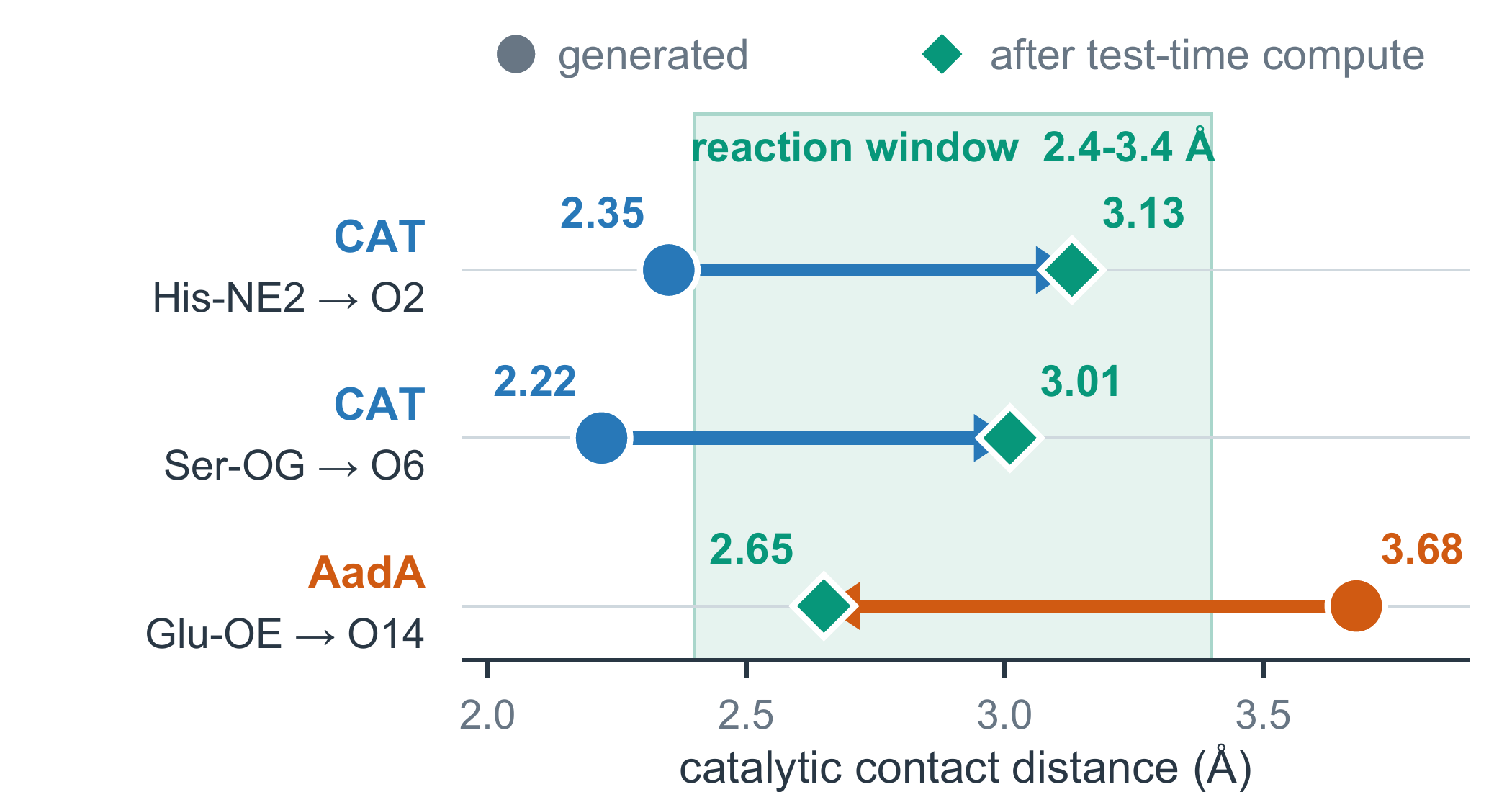}
\caption{Opposite-signed errors and their correction. Circles are generated medians, diamonds are post-realization
medians, and the band is the reaction window. CAT enters from below and AadA from above using reaction-specific
targets through the same interface.}
\label{fig:opp}
\end{figure}

\paragraph{Evidence-grounded target ranges.} For the CAT general-base contact, the median distance across
twelve non-target M-CSA acyltransferases of the same reaction class is $2.83$~\AA{}. In ten of the twelve
enzymes, this contact falls within the evaluation window (Table~\ref{tab:master}). These measurements provide an empirical reference
for interpreting the same contact in generated candidates.

\paragraph{Controlled specification perturbations.} With the generator held fixed, the general-base contact
falls within the reaction window in $8/8$ designs under the intact AME specification. The rate falls to $0/8$
after atom--role scrambling and $0/8$ after rigid displacement, with median distances of $5.59$ and
$8.25$~\AA{}, respectively (Table~\ref{tab:master}, block~A). The generated contact geometry thus responds to both
the specified atom--role assignments and their spatial arrangement.

\subsection{R2E-Flow Learns Local Structural Organization}
We evaluate adaptation independently of test-time refinement by refolding generated sequences with ESMFold under
matched sampling, without intervening inverse-folding or packing.

\paragraph{Independent sequence refolding.} Both arms use the same intermediate, specification,
chain length, sampling protocol, and evaluation. The adapted arm updates $10.85$M parameters under the joint flow,
catalytic-contact, and physical objectives. Under matched sampling ($n{=}48$ per arm), histidine
C$\alpha$-RMSD falls $1.30\to0.76$~\AA{} ($p{=}0.018$); serine and designability move in the same direction as
trends. Because ESMFold refolds each design's sequence independently, the readout is separate from the training
loss: it asks whether the sequence itself encodes the intended local organization, not whether sampled coordinates
score well under the objective.

\paragraph{Catalytic-residue and control readouts.} Across the same refolds, specified catalytic residues improve
$2.37\to1.24$~\AA{} ($48\%$, $p{=}0.021$), while burial-matched controls in the same designs move
$0.65\to0.58$~\AA{} ($11\%$, $p{=}0.34$). Burial-matched residues provide a structural control for interpreting
changes at the specified catalytic residues in the same independently refolded designs.

\paragraph{From local organization to joint contact geometry.} Independent refolding captures adaptation gains
beyond the $15\%$ versus $16\%$ generated joint-contact rates (Table~\ref{tab:abl}c): the generated sequences better support local
structural organization. Simultaneous functional-atom placement is assessed separately
(Table~\ref{tab:master}): evaluated weightings move individual contacts, but improving histidine trades against
serine and none raises joint satisfaction above $16\%$. Coarse motif compatibility is learnable globally, whereas coupled
functional-atom geometry remains difficult to correct through these global weights alone. The frozen representation
is not the ceiling: encoding a native enzyme and decoding against its backbone gives catalytic side-chain RMSD of
$0.07$--$0.2$~\AA, locating the residual in the generative trajectory rather than the decoder. This motivates
candidate-level realization rather than treating a training weight as a universal local optimizer.

\subsection{Reaction-Specific Specifications Diagnose Opposite Geometric Errors}
The same specification-based audit identifies reaction-specific error directions. CAT designs retain the His/Ser
dyad but place contacts \emph{too tightly}. In Figure~\ref{fig:opp}, the median His-NE2$\to$O2
distance is $2.35$~\AA{} and the median Ser-OG$\to$O6 distance is $2.22$~\AA{}.
AadA retains the Glu, nucleotidyl intermediate, and both $\mathrm{Mg}$ in $8/8$ generations, but places the general
base \emph{too loosely}: median Glu-OE$\to$O14 is $3.68$~\AA, with $0/8$ in band. Thus one model shows
opposite-signed errors on two mechanistically distinct reactions (Figure~\ref{fig:opp}).

\begin{figure*}[t]
\centering
\includegraphics[width=0.96\textwidth]{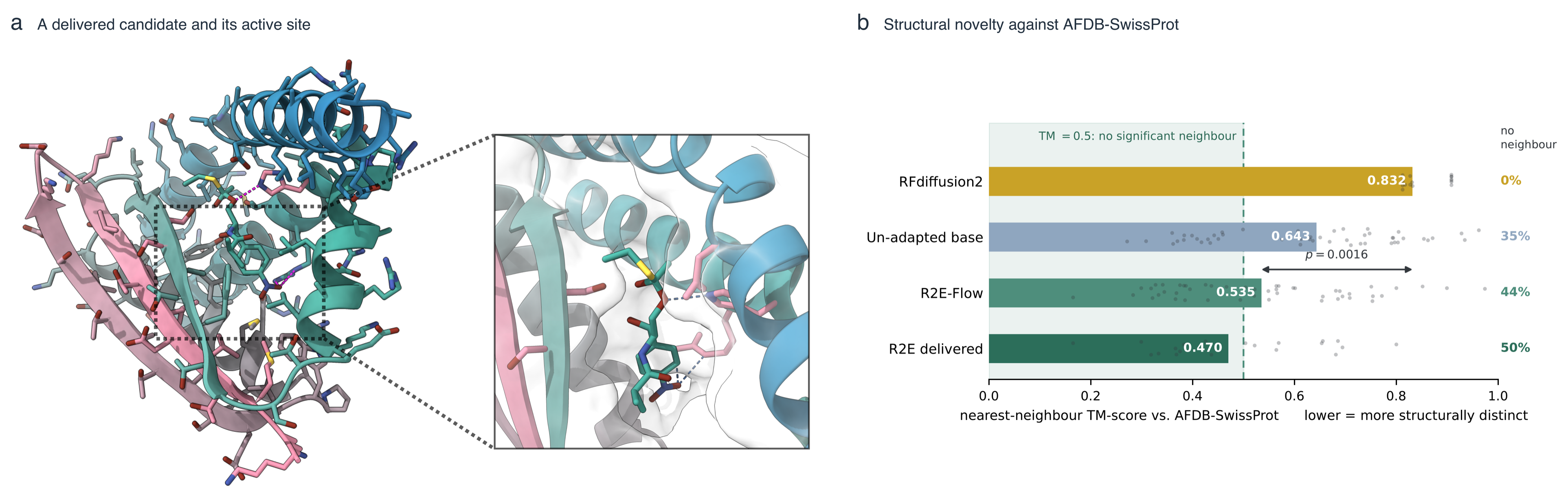}
\caption{Delivered candidate and structural novelty. (a) A candidate after specification-guided realization,
including its catalytic pocket. (b) Nearest-neighbour TM against AFDB-SwissProt; points are designs and bars are arm
medians (lower is more distinct).}
\label{fig:enz}
\end{figure*}

The opposite error directions motivate correction against reaction-specific target ranges. Each reaction supplies
its own two-sided range, allowing the same procedure to detect and correct both overly tight and overly loose
contacts.

\subsection{The Same Specification Carries Designs from Diagnosis to Candidate}
\begin{table}[t]
\centering
{\small
\begin{tabular*}{\columnwidth}{@{\extracolsep{\fill}}lrrr@{}}
\toprule
Variant & His & Ser & joint \\
\midrule
\rowcolor{black!7}
\multicolumn{4}{@{}l}{\emph{(a) Specification content}\, ($n{=}8$; in-window \%)}\\
Intact AME           & \textbf{100} & --- & --- \\
Scrambled atom/role  & 0 \dn{100} & --- & --- \\
Rigid-displaced motif& 0 \dn{100} & --- & --- \\
\addlinespace[3pt]
\rowcolor{black!7}
\multicolumn{4}{@{}l}{\emph{(b) Adaptation readouts}\, ($n{=}48$; C$\alpha$ error reduced, \%)}\\
Specified catalytic residues & \textbf{48} & \multicolumn{2}{r}{$p{=}0.021$} \\
Burial-matched controls & 11 & \multicolumn{2}{r}{$p{=}0.34$} \\
\addlinespace[3pt]
\rowcolor{black!7}
\multicolumn{4}{@{}l}{\emph{(c) Test-time compute (TTC)}\, (in-window \%)}\\
R2E-Flow, generated & 26 & 20 & 16 \\
\quad$+$ test-time compute & \textbf{95} \up{69} & \textbf{85} \up{65} & \textbf{84} \up{68} \\
Un-adapted base, generated & 31 & 44 & 15 \\
\quad$+$ the same procedure & 96 \up{65} & 73 \up{29} & 71 \up{56} \\
\bottomrule
\end{tabular*}
}
\caption{Specification control, adaptation, and test-time realization. Corrupting the specification removes the
intended general-base contact; refolding compares structural changes at specified catalytic and control residues;
and test-time realization increases individual and joint contact satisfaction.}
\label{tab:abl}
\end{table}

\paragraph{Bidirectional test-time correction.} Because $C_R$ specifies a target rather than a direction, the same
procedure relieves CAT over-compression and draws AadA's loose general base inward. Across $39$ measured CAT contacts, over-compression falls from $87\%$ to $0\%$ and
contact-level reaction-window satisfaction rises from $23\%$ to $90\%$. The per-design joint rate rises
from $16\%$ to $84\%$ (Table~\ref{tab:abl}c). The contact-level rate counts each measured contact separately. The joint rate counts a design only when both contacts fall within their respective windows. Thus, a well-placed contact cannot compensate for a missed one.
For AadA, the median general-base
distance moves $3.68\to2.65$~\AA{} and $6/8$ enter the band. In both cases the corrected geometry persists after
restraint release and re-minimization.
For AadA, the closest protein--$\mathrm{Mg}$ contact moves $6.55\to3.10$~\AA{} and its in-band fraction also reaches
$6/8$; both contacts pass jointly in $4/8$. Designability rises from $62.5\%$ to $75.0\%$ over the same set.

\paragraph{Delivered candidates.} ESMFold self-consistency classifies $70\%$ of CAT and $62\%$ of AadA designs as
designable, while every arm's median global sequence identity is below $25\%$. In the protocol-matched comparison,
specification-aware adaptation shows trends toward higher designability ($p{=}0.19$) and greater structural
distinctness ($p{=}0.11$): median nearest-neighbour TM falls $0.643\to0.535$, and the fraction with no
AFDB-SwissProt neighbour above $\mathrm{TM}{=}0.5$ rises $35.4\%\to43.8\%$. The designability-selected delivered
set ($n{=}20$) reaches a median of $0.470$ (Figure~\ref{fig:enz}).
The two searches measure complementary things: global identity tests whether a design copies a known sequence,
whereas nearest-neighbour TM asks whether its fold has a close database analogue. A delivered candidate clears both
while remaining designable. The same named catalytic relations guide generation and candidate assessment,
while refolding and database searches provide complementary structural readouts.

\paragraph{Contextual reference.} In the same AFDB-SwissProt search, median length-normalized nearest-neighbour TM-scores are
$0.832$ for RFdiffusion2 CAT samples and $0.535$ for R2E-Flow ($p{=}0.0016$).
We assess geometry and clashes within each protocol. RFdiffusion2 consumes a supplied motif. R2E constructs catalytic
requirements from reaction evidence and uses them for conditioning and functional-atom supervision; their
geometric content can, in principle, be adapted to motif scaffolding. Task-level comparison requires aligned
catalytic inputs, generation budgets, downstream processing, and evaluation.
\section{Discussion}

R2E connects reaction knowledge to all-atom generative modeling through individual catalytic contacts.
Agent-RAG records the evidence for each contact, and R2E-Flow uses the specified relationships to condition
joint sequence--structure generation and to supervise the decoded functional atoms. With the generator held fixed,
perturbing the supplied specification shifts the resulting contact geometry.

Independent refolding and contact measurements reveal two levels of structural organization. After
adaptation, the generated sequences better support the intended local placement of catalytic residues.
Even when a residue occupies its intended region, its side-chain functional atom can lie outside the
specified range. Measuring both levels shows where the sequence supports the local structure and where
refinement improves the geometry of individual contacts.

For CAT, joint contact evaluation reveals a difference between the models that is largely obscured
by the histidine contact alone (Table~\ref{tab:abl}c). Under the same refinement procedure,
the base model and R2E-Flow achieve comparable histidine satisfaction ($96\%$ and $95\%$, respectively).
R2E-Flow achieves higher serine satisfaction ($85\%$ vs.\ $73\%$) and joint satisfaction
($84\%$ vs.\ $71\%$). The close correspondence between serine and joint satisfaction in both models
highlights the importance of evaluating how multiple catalytic requirements are realized together within a single design.

CAT and AadA illustrate the value of measuring how far and in which direction a contact deviates
from its target. Generated CAT contacts tend to be too short, whereas the general-base contact in AadA tends
to be too long. Using the target range for each reaction, the same refinement procedure corrects these
opposing deviations. The improvements persist after restraint release.

The shared specification gives each geometric measurement a chemical interpretation. A contact distance
can be read alongside the catalytic role of the atoms involved, the evidence for the target range, and the
uncertainty associated with that evidence. This traceability connects a requirement derived from reaction
knowledge to its realization in an individual design.
\section{Conclusion}

R2E grounds joint all-atom generation in reaction-derived catalytic specifications. R2E-Flow uses structured
conditioning and decoded functional-atom supervision to jointly generate sequence, backbone, and side chains.
Controlled interventions, independent refolding, and post-release checks support conditional control, learned local
organization, and catalytic-geometry realization, with the same specification guiding candidate diagnosis and
correction across CAT and AadA.

\bibliography{references}

\end{document}